\RequirePackage[T1]{fontenc}
\documentclass[letterpaper,10pt,conference]{ieeeconf}
\IEEEoverridecommandlockouts
\usepackage{iftex}
\ifPDFTeX\usepackage[utf8]{inputenc}\fi
\usepackage{times,amsmath,amssymb}
\usepackage{graphicx,booktabs,array,tabularx}
\usepackage[table]{xcolor}
\usepackage{cite,url,tikz}
\usepackage{multirow}
\usetikzlibrary{arrows.meta,positioning,calc,fit}
\newcommand{\avg}{\operatorname{mean}}
\newcommand{\cosim}{\operatorname{cos}}

\makeatletter

\def\@IEEEsectpunct{.\ \,}
\newcommand{\teasercaption}[2]{%
  \begingroup\def\@captype{figure}\caption{#1}\label{#2}\endgroup}
\makeatother

\usepackage[hidelinks]{hyperref}

\title{\LARGE\bf Learn from Color, Deploy without it:\\ Open-Vocabulary LiDAR Segmentation across Sensors
}
\author{Shenbagaraj Kannapiran$^{1}$, Junmin Liu$^{1}$, Ian Miller$^{2}$, Vibhor Sood$^{2}$,\\
Eric Eaton$^{1}$ and Camillo Jose Taylor$^{1}$\\[2pt]
{\small $^{1}$GRASP Laboratory, University of Pennsylvania \qquad $^{2}$Burro}%
\thanks{The DARPA Triage Challenge provided primary support for this research under award HR00112420305. This material is based upon work supported by the U.S. National Science Foundation under Cooperative Agreement No. 2433450. Any opinions, findings, conclusions, or recommendations expressed in this material are those of the authors and do not necessarily reflect the views of DARPA or the U.S. Government.}}
\IEEEaftertitletext{%
  \vspace{-1.0\baselineskip}%
  \begin{minipage}{\textwidth}
  \centering
  \includegraphics[width=\textwidth]{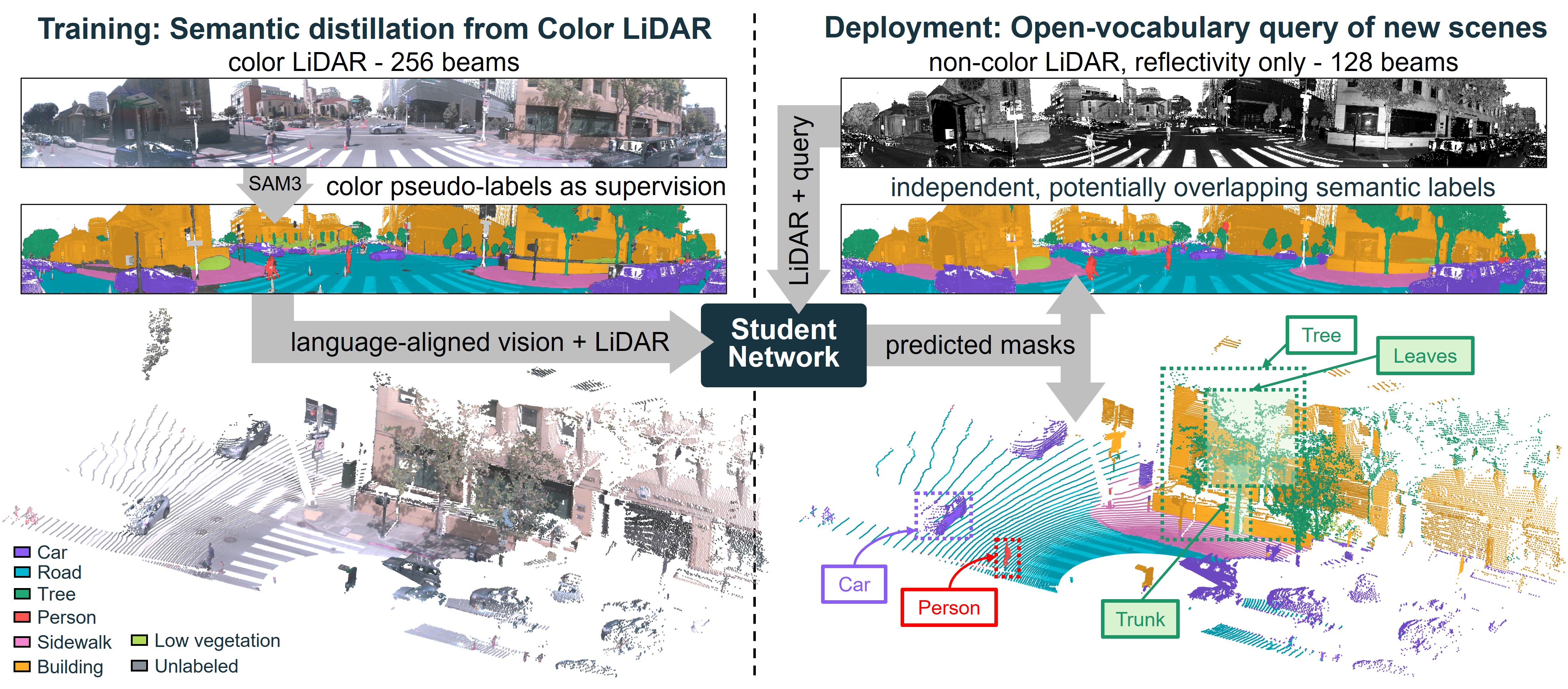}
  \vspace{-1.35em}
  \teasercaption{\textbf{Our approach distills semantics from color-LiDAR pseudo-labels, enabling it to perform open-vocabulary query-driven segmentation of LiDAR-only scans.} A 256-beam Ouster studio scan supplies LiDAR and associated color with SAM3 pseudo-labels to train the student network (left). Given a new 128-beam scan and text queries, the network predicts independent, potentially overlapping semantic masks (right).}{fig:teaser}
  \vspace{0.25em}
  \end{minipage}%
}

\begin{document}
\maketitle
\thispagestyle{empty}\pagestyle{empty}
\bstctlcite{IEEEexample:BSTcontrol}

\begin{abstract}

Recent color LiDAR releases record appearance alongside 3D measurements, opening a path to automatic segmentation supervision that can benefit sensors without color capability. We use visual foundation models to generate semantic pseudo-labels, independent query masks, and language-aligned region features from these recordings, then distill both forms of supervision into a text-queryable LiDAR network. To accommodate differences in sensor sampling, a residual angular canonicalizer maps calibrated rays from native beam layouts to a shared grid. With color processing confined to supervision generation, the trained network predicts semantic labels and independent text-conditioned masks from LiDAR measurements and calibration alone, allowing related concepts such as "tree" and "tree trunk" to select overlapping regions. Frozen-model evaluation achieves 71.30\%, 55.13\%, and 59.09\% mIoU on unseen PandaSet, GOOSE, and SemanticPOSS data under a shared five-class taxonomy of vehicle, ground, building, person, and vegetation. Complementary studies examine KITTI fine-tuning, indoor teacher agreement, and reduced beam density, connecting automatic pseudo-label generation to reusable segmentation for robotic perception.
Code, the color LiDAR dataset, and an interactive demo are available at \href{https://k-shenbagaraj.github.io/learn-from-color/}{\mbox{\textcolor{blue!65!black}{k-shenbagaraj.github.io/learn-from-color/}}}.
\end{abstract}

\section{Introduction}

Color LiDAR can improve robot perception without becoming a deployment requirement. Recent releases of native color LiDAR, including Ouster's Rev8 family, associate color with individual returns, providing aligned visual and geometric data~\cite{ousterrev8}. We exploit these associations to train a network that predicts semantic labels and text-conditioned masks from LiDAR measurements and calibration alone (Fig.~\ref{fig:teaser}). The paired visual-geometric features of color LiDAR enable visual foundation models to generate labels tied to 3D points, which are treated as pseudo-labels for downstream segmentation, and their semantic information is distilled into a text-queryable network. In this formulation, richer sensing via color LiDAR supplies supervision during training rather than additional inference inputs. Our approach makes this semantic information available on existing non-color LiDARs, even when their beam layouts differ from those used to generate the supervision. The network can be queried with open-vocabulary text on LiDAR-only scans, labeling task-relevant objects and regions without retraining.


Visual distillation across perceptual modalities has shown past success. OpenScene \cite{openscene} transfers image-language features to 3D, while Better Call SAL \cite{sal} combines visual masks and region features to learn text-classifiable LiDAR segments. We build on this foundation, but address the additional challenge of reusing the resulting perception model across sensor sampling geometries. This requires accounting for how each LiDAR samples the scene, because a range-image row has no consistent physical meaning across beam layouts. Changes in beam count, elevation spacing, and field of view alter both the observed surfaces and their image locations; resizing alone cannot align viewing directions. Transferring across modalities therefore leaves this second problem: accounting for the physical sampling differences between sensors used for training and those at deployment.

We address this problem with a {\em residual angular canonicalizer} that gives features a common directional reference before semantic processing.  The canonicalizer maps calibrated native rays to a shared grid, combining hard geometric projection that anchors the representation to measured geometry with learned measurement and feature residuals. The learned local aggregation accounts for angular distance, unequal beam spacing, and measurement validity, while zero initialization preserves the geometric projection as the starting representation. 
Unlike LiDAR-upsampling methods \cite{iln,tulip}, our canonicalizer produces semantic features rather than the reconstruction of missing returns. Our approach pairs this representation with {\em beam-subset training}, which varies the sampling density and elevation coverage of real source beams to expose the network to different sampling layouts while retaining the actual source measurements and their calibrated physical viewing directions. Together, these components enable the same downstream network to process varying native beam counts and elevation patterns through a common measurement-and-calibration interface. 

\begin{figure*}[t]
\centering
\includegraphics[width=\textwidth]{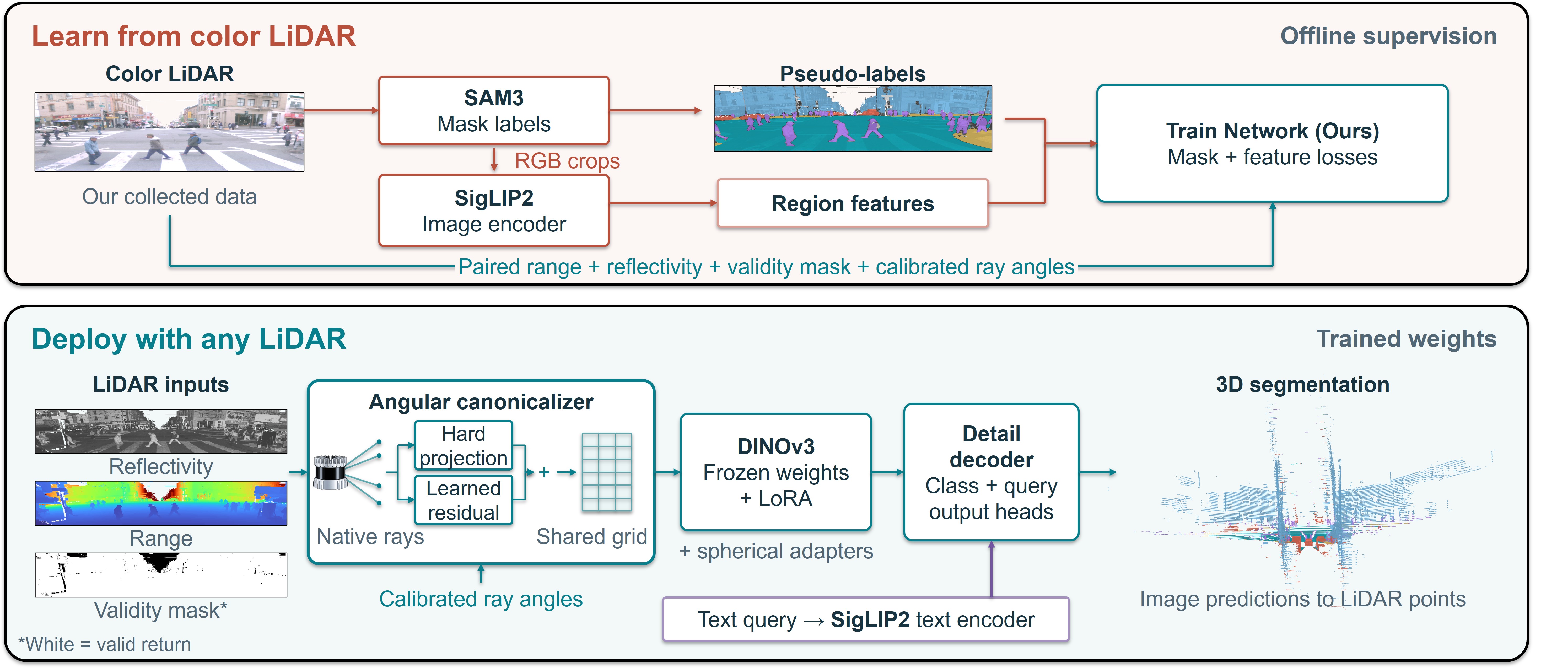}
\vspace{-5mm}
\caption{\textbf{Distilling color-LiDAR supervision into a queryable LiDAR-only network.} During offline supervision generation, SAM3 provides semantic and query masks, while SigLIP2 provides language-aligned region descriptors from color-associated LiDAR scans. The student uses only LiDAR measurements and calibration: a residual angular canonicalizer maps range, reflectivity, and validity from native calibrated rays onto a shared angular grid. An adapted DINOv3 encoder and detail decoder then predict semantic labels and independent text-conditioned masks. The example shows a real Ouster scan with a retained 64-beam subset as student input; white indicates valid returns in the validity mask.}
\label{fig:overview}
\end{figure*}

Using this shared representation, we train a LiDAR-only student from complementary spatial and language supervision generated offline from color-associated scans (Fig.~\ref{fig:overview}). SAM3~\cite{sam3} supplies semantic and query masks that identify where concepts occur, while SigLIP2~\cite{siglip2} supplies region descriptors that connect their appearance to text. Learning from these complementary targets allows the student to predict both fixed-vocabulary semantic labels and independent masks for user-specified queries. In contrast to the segment-level text classification in Better Call SAL, the closest method to ours, our student scores each query independently at every grid cell. This dense formulation allows related concepts, such as ``tree'' and ``tree trunk,'' to select overlapping semantic extents. The result is a queryable network that can be deployed across LiDARs with differing calibrated beam layouts, with color processing confined to pseudo-label generation. 
Our contributions include:
\begin{itemize}
\item {\bf Cross-layout angular representation}: a residual canonicalizer and beam-subset training that combine calibrated geometric projection with learned local aggregation for reuse across LiDAR sampling layouts.
\item {\bf Color-LiDAR supervision}: a pipeline to transfer semantic masks, independent query targets, and region-language descriptors while preserving their associations with measured returns.
\item {\bf Dense, text-queryable LiDAR perception}: a distilled network that learns language-aligned LiDAR features, supporting independent, overlapping query masks without color input at deployment.
\end{itemize}

We evaluate on semantic segmentation, physical-sensor transfer, and controlled beam reduction. On SemanticKITTI, pseudo-label training achieves 43.04\% mIoU, increasing to 66.54\% with KITTI fine-tuning. A separate frozen-model study covers seven sensor settings, including unseen nuScenes, KITTI, PandaSet, GOOSE, SemanticPOSS, and RELLIS-3D data. Indoor teacher-agreement measurements and text-query examples examine the network's dense segmentation outputs, while beam-reduction and runtime measurements assess its behavior under changing input density.

\section{Related Work}
\label{sec:related}
\subsection{LiDAR representations and visual backbones}
LiDAR segmentation methods organize irregular measurements into structured representations. 
PointNet++~\cite{pointnetpp}, KPConv~\cite{kpconv}, and Cylinder3D~\cite{cylinder3d} operate on point neighborhoods or spatial partitions, while RangeNet++~\cite{rangenetpp} and SalsaNext~\cite{salsanext} arrange measurements by viewing direction to obtain an image-like representation. RangeViT~\cite{rangevit} and RangeFormer~\cite{rangeformer} extend range-view processing with transformers, and RangeSAM~\cite{rangesam} adapts SAM~2's Hiera encoder via a measurement stem and attention suited to range-view geometry. 
In contrast to range-view methods whose rows inherit a sensor’s native beam layout, we map calibrated native elevations to a common angular grid before applying a visual backbone, enabling transfer across sensor layouts.

\subsection{Visual and language supervision for LiDAR}
Visual distillation transfers image representations to LiDAR via spatial correspondences. SLidR~\cite{slidr} aligns image superpixels with point regions, while SEAL~\cite{seal} uses foundation-model segments and spatial-temporal consistency. ScaLR~\cite{scalr} studies how teacher choice, backbone design, and paired-data diversity affect this transfer. Recent approaches include token lifting in TOLiD~\cite{tolid} and sparse-view learning with visual distillation in Vernata~\cite{vernata}. 
Like these methods, we distill visual supervision into LiDAR features; unlike them, our paired color-LiDAR measurements directly associate visual supervision with individual returns, while our calibrated angular representation facilitates transfer.

Language-aligned supervision enables 3D predictions to be queried with text by connecting geometric features to an image-text embedding space. OpenScene~\cite{openscene} distills lifted image features into a 3D branch, and CLIP2Scene~\cite{clip2scene} adds semantic and spatial-temporal guidance. Better Call SAL~\cite{sal}, the closest segment-anything LiDAR precedent, transfers SAM masks and MaskCLIP region features to learn segments classified with text embeddings. SAL-4D~\cite{sal4d} extends visual supervision to tracklets, while LOSC~\cite{losc} consolidates labels across spatial, temporal, and augmentation views. 
We similarly distill language-aligned visual features, but score text queries directly through dense cell embeddings rather than classifying a precomputed segment partition. This permits independently queried masks to overlap and couples open-vocabulary prediction with our cross-layout representation.

\subsection{Sensor generalization and calibration}
Sensor-transfer methods address changes in sampling, scene distribution, or measurement response. Complete \& Label~\cite{complete} uses surface completion to reduce sampling differences, while xMUDA~\cite{xmuda} learns from unlabeled target-domain images and points. LiDomAug~\cite{lidomaug} renders alternative sensor configurations, multiple-density-domain learning~\cite{multidensity} broadens source sampling distributions, and 3DLabelProp~\cite{labelprop} uses sequential geometry and label propagation. TerraSeg~\cite{terraseg} studies heterogeneous sensors for binary ground segmentation. 
These approaches address sensor shift through completion, domain adaptation, or simulated/augmented sampling. Our beam-subset training instead varies density and coverage using actual source returns and their angles, while the angular canonicalizer provides a shared representation without target-specific adaptation.

Radiometric calibration complements angular calibration by addressing variation in measured return strength. \emph{Reflectivity Is All You Need!}~\cite{reflectivity} corrects intensity for range, incidence angle, and near-range effects, and studies cross-sensor 
calibration. Our method focuses on angular sampling, using numerical normalization of the supplied return-strength channel alongside calibrated viewing directions.

\subsection{Learned angular resampling}
Learned interpolation provides a direct precedent for aggregating neighboring rays into representations with different angular sampling. The Implicit LiDAR Network~\cite{iln} predicts interpolation weights for continuous-resolution range queries, and TULIP~\cite{tulip} adapts transformer processing for LiDAR upsampling. 
Where these methods learn to reconstruct measurements at new angular resolutions, our canonicalizer combines hard geometric projection with learned measurement and feature residuals to construct a shared representation for segmentation across native sensor layouts.

\section{Methodology}
\label{sec:method}
\subsection{Overview and representation}
\label{sec:representation}
Our method trains a queryable student network using masks and region descriptors generated offline from color-LiDAR recordings (Fig.~\ref{fig:overview}). The student maps LiDAR measurements to a shared angular grid, then extracts features with an adapted visual backbone to predict semantic labels and text-conditioned masks.

Each native measurement consists of range $r_{ij}$, return strength $\rho_{ij}$, and validity $m_{ij}$, where $i$ indexes beams and $j$ indexes aligned azimuth columns. Calibration supplies beam elevation $\theta_i$ and column azimuth $\phi_j$, linking measurements to physical viewing directions. We use \emph{reflectivity} as shorthand for the available return-strength channel, which may instead be intensity on a particular sensor. After sensor-specific decoding, preprocessing aligns azimuths to a shared 1024-column grid, and the canonicalizer maps native elevations to fixed row centers $\bar\theta_k$.

Two support sets distinguish segmentation from completion by specifying where measurements and supervision are available. \emph{Observed support} contains cells with retained LiDAR measurements, while \emph{reference support} contains all labeled cells in the original source scan. Predictions on reference support outside observed support represent semantic completion, whereas observed-return evaluation scores only retained measurements. Mask losses use reference support, and region-language losses use observed support to align descriptors with measured returns.

\subsection{Residual angular canonicalization}
The canonicalizer assigns a common directional meaning to features from different beam layouts by combining a geometric anchor with learned local corrections. A hard projection preserves measured geometry, while two residual branches aggregate neighboring measurements and features using calibrated elevations throughout the construction.

\subsubsection{Geometric anchor}
The hard projection $b_{kj}$ stores normalized reflectivity, range, and validity at canonical cell $(k,j)$ by binning returns according to elevation. When returns share a cell, we retain the closest one with source indices breaking ties, while empty cells remain zero. Range is clipped and scaled by a maximum distance, and reflectivity is normalized using quantiles of valid measurements within the canonical field of view. Both residual branches share this normalization to keep their measurement values comparable.

\subsubsection{Local angular aggregation}
For each canonical row $k$, we select the $K$ nearest native beam elevations to form $\mathcal N_k$. Neighbor selection precedes validity masking, so an invalid return is not replaced by a more distant beam. The weight of a neighboring measurement is given by 
\begin{equation}
 \alpha_{kij}=
 \frac{m_{ij}w_i\exp[-\delta_{ki}^2/2+f_\psi(\delta_{ki})]}
 {\sum_{\ell\in\mathcal N_k}m_{\ell j}w_\ell
 \exp[-\delta_{k\ell}^2/2+f_\psi(\delta_{k\ell})]} \enspace.
 \label{eq:kernel}
\end{equation}
Here $\delta_{ki}=(\bar\theta_k-\theta_i)/\sigma$ is the angular offset normalized by a positive bandwidth $\sigma$, and $w_i$ is a trapezoidal angular width accounting for unequal beam spacing. The scalar network $f_\psi$ learns a correction to the Gaussian distance prior, following normalized kernel averaging with a learned weighting profile $\alpha$~\cite{iln}. Weights $\alpha$ sum to one whenever a valid neighbor exists and are all zero for empty neighborhoods.

We use these weights to aggregate both the measurement vector $v_{ij}$, containing normalized reflectivity, range, and validity, and its shared pointwise encoding $h_{ij}=E(v_{ij})$. The measurement average $u$ interpolates the input channels, while $q$ aggregates learned descriptions of the same returns:
\begin{equation}
 u_{kj}=\sum_{i\in\mathcal N_k}\alpha_{kij}v_{ij} 
 \qquad
 q_{kj}=\sum_{i\in\mathcal N_k}\alpha_{kij}h_{ij} \enspace.
 \label{eq:aggregation}
\end{equation}
The encoder $E$ processes the measurement channels, and calibrated angles determine the weights $\alpha$. 

\subsubsection{Residual representation}
The canonical feature combines the geometric anchor with the measurement and feature corrections via
\begin{equation}
 Z_{kj}=L(b_{kj})+
 L\!\left(s_{kj}g\odot(u_{kj}-b_{kj})\right)+Aq_{kj}\enspace,
 \label{eq:canonicalizer}
\end{equation}
where the fixed operator $L$ pads the three measurement channels with zeros, $g$ is a learned channel gate, and $A$ is a bias-free linear projection. The indicator $s_{kj}$ suppresses the measurement correction when no valid neighbor exists, preserving the anchor in that branch. Initializing $g$ and $A$ to zero gives $Z=L(b)$ exactly, so the student matches the hard-projection model at initialization when downstream weights are identical. This applies the zero-initialized gating principle of ReZero~\cite{rezero} to angular measurement and feature residuals.

\subsection{Semantic and text-conditioned prediction}
The student combines broad scene context from a visual encoder with direct access to local LiDAR measurements. A pointwise stem maps $Z$ to the input channels of pretrained DINOv3~\cite{dinov3}, whose base weights remain frozen while LoRA~\cite{lora} adapts the attention query and value projections. Spherical adapters introduce local elevation and azimuth convolutions, with circular azimuth padding at the panorama boundary. A detail decoder fuses transformer features with a feature pyramid computed directly from $Z$, providing a separate path for fine spatial information.

Two prediction heads convert the decoded features into fixed-vocabulary labels and text-conditioned responses. The semantic head applies a softmax over the class vocabulary, while the language head projects each cell into the embedding space of a matched SigLIP2 image-text model~\cite{siglip2}. For cell embedding $z_p$ and text embedding $t_q$, the query score is
\begin{equation}
 \pi_{pq}=\operatorname{sigmoid}
 \!\left(\gamma\cosim(z_p,t_q)+\beta\right),
 \label{eq:queries}
\end{equation}
where $\gamma=\exp(\min(a,\log 100))$ is a learned positive scale and $\beta$ is a learned bias. This is the scaled cosine-plus-bias sigmoid form used by SigLIP~\cite{siglip}, applied to dense LiDAR features. Training uses logits for numerical stability, and inference uses the sigmoid outputs as query scores.

Scoring queries independently allows related concepts to select overlapping regions, while an exclusive taxonomy is obtained by taking the highest-scoring query at each point. We use this latter rule in the five-class sensor evaluation, encoding new prompts with the frozen text encoder and caching their embeddings for repeated use.

\subsection{Learning from color-associated scans}
\subsubsection{Teacher targets}
Color-associated scans provide spatial and language supervision through a shared correspondence between visual targets and measured returns. We use SAM3~\cite{sam3} to produce semantic proposals and independent query masks, retaining overlapping positives for query targets. Each semantic label comes from the highest-confidence accepted proposal, while cells without an accepted target are ignored. Color and measurement identifiers undergo the same destaggering permutation to align azimuths across native rows, then carry teacher targets to the LiDAR grid while preserving their return associations.

\subsubsection{Mask objectives}
The semantic objective $\mathcal L_{\rm sem}$ combines class-weighted cross-entropy with Dice overlap loss, weighting both terms by teacher confidence. Dice is averaged over classes with positive supervised support, so the objective uses accepted teacher regions while excluding cells without semantic targets.

The query-mask objective $\mathcal L_{\rm text}$ combines independent binary cross-entropy with a Dice term for queries having positive targets. Cross-entropy balances positive and negative cells within each query and weights positive terms by teacher confidence, whereas Dice uses binary masks without confidence weighting. Queries without a teacher mask contribute negative-only supervision through a separately adjustable aggregate weight, preventing a large vocabulary from overwhelming positive queries. These negative targets represent teacher non-detection and consequently do not verify that a concept is absent from the scene.

\begin{table*}[t]
\centering
\caption{\parbox{\linewidth}{%
  \fontsize{8}{8.5}\selectfont
  ~\\[0.5em]
  \textbf{SemanticKITTI validation segmentation.}
  \normalfont{Class IoU and mIoU (\%, higher is better). Published supervised results are reported by RangeSAM~\cite{rangesam}. mIoU includes all 19 classes. Bold marks column maxima across the listed settings. Our rows show pseudo-label-only training and subsequent KITTI fine-tuning, illustrating transfer from automatically generated supervision to benchmark-specific adaptation.}}
  }
\label{tab:outdoor}
\setlength{\tabcolsep}{2.15pt}
\renewcommand{\arraystretch}{1.16}
\resizebox{\textwidth}{!}{%
\begin{tabular}{@{}l@{\hspace{6pt}} l*{20}{r}@{}}
\toprule
\multicolumn{2}{l}{Method} & mIoU & car & bicy. & moto. & truck & o.veh. & person & b.clst & m.clst & road & park & walk & o.grnd & build. & fence & veget. & trunk & terr. & pole & sign\\
\midrule
\multirow{9}{*}{%
  \rotatebox[origin=c]{90}{%
    \shortstack[c]{Supervised methods,\\[-3pt]
    as reported by RangeSAM}%
  }%
}
& KPRNet & 63.1 & 95.5 & 54.1 & 47.9 & 23.6 & 42.6 & 65.9 & 65.0 & 16.5 & \textbf{93.2} & \textbf{73.9} & \textbf{80.6} & 30.2 & 91.7 & 68.4 & 85.7 & 69.8 & 71.2 & 58.7 & 64.1\\
& Lite-HDSeg & 63.8 & 92.3 & 40.0 & 55.4 & 37.7 & 39.6 & 59.2 & 71.6 & 54.3 & 93.0 & 68.2 & 78.3 & 29.3 & 91.5 & 65.0 & 78.2 & 65.8 & 65.1 & 59.5 & \textbf{67.7}\\
& MPF & 55.5 & 93.4 & 30.2 & 38.3 & 26.1 & 28.5 & 48.1 & 46.1 & 18.1 & 90.6 & 62.3 & 74.5 & 30.6 & 88.5 & 59.7 & 83.5 & 59.7 & 69.2 & 49.7 & 58.1\\
& FIDNet & 59.5 & 93.9 & 54.7 & 48.9 & 27.6 & 23.9 & 62.3 & 59.8 & 23.7 & 90.6 & 59.1 & 75.8 & 26.7 & 88.9 & 60.5 & 84.5 & 64.4 & 69.0 & 53.3 & 62.8\\
& RangeViT & 64.0 & 95.4 & 55.8 & 43.5 & 29.8 & 42.1 & 63.9 & 58.2 & 38.1 & 93.1 & 70.2 & 80.0 & 32.5 & 92.0 & 69.0 & 85.3 & 70.6 & 71.2 & 60.8 & 64.7\\
& CENet & 64.7 & 91.9 & 58.6 & 50.3 & 40.6 & 42.3 & 68.9 & 65.9 & 43.5 & 90.3 & 60.9 & 75.1 & 31.5 & 91.0 & 66.2 & 84.5 & 69.7 & 70.0 & 61.5 & 67.6\\
& MaskRange & 66.1 & 94.2 & 56.0 & 55.7 & 59.2 & 52.4 & 67.6 & 64.8 & 31.8 & 91.7 & 70.7 & 77.1 & 29.5 & 90.6 & 65.2 & 84.6 & 68.5 & 69.2 & 60.2 & 66.6\\
& RangeFormer & \textbf{73.3} & \textbf{96.7} & \textbf{69.4} & \textbf{73.7} & 59.9 & \textbf{66.2} & 78.1 & \textbf{75.9} & 58.1 & 92.4 & 73.0 & 78.8 & 42.4 & \textbf{92.3} & \textbf{70.1} & \textbf{86.6} & \textbf{73.3} & \textbf{72.8} & 66.4 & 66.6\\
& RangeSAM & 60.9 & 91.7 & 42.0 & 44.3 & 41.2 & 36.1 & 55.9 & 54.4 & 30.2 & 92.2 & 67.5 & 77.2 & 28.6 & 89.8 & 62.8 & 84.5 & 66.9 & 69.8 & 58.9 & 62.4\\
\midrule
\multicolumn{2}{l}{Ours (pseudo-label training)} & 43.04 & 81.71 & 9.00 & 41.36 & 67.19 & 58.40 & 74.01 & 1.04 & 0.00 & 91.91 & 0.00 & 69.96 & 0.00 & 74.93 & 43.88 & 82.99 & 22.78 & 0.19 & 47.00 & 51.45\\
\multicolumn{2}{l}{Ours (KITTI fine-tuned)} & 66.54 & 93.26 & 41.04 & 60.34 & \textbf{76.22} & 62.99 & \textbf{78.44} & 57.24 & \textbf{59.98} & 92.94 & 48.08 & 78.91 & \textbf{49.41} & 78.88 & 49.57 & 86.12 & 49.49 & 69.57 & \textbf{69.21} & 62.59\\
\bottomrule
\end{tabular}}
\end{table*}

\subsubsection{Region-language objectives}
Region descriptors complement explicit masks by transferring the teacher's image-text features to local groups of LiDAR returns. A frozen SigLIP2 image encoder describes accepted color crops with neutral-gray backgrounds, while proposal confidence and image-text consistency filter unreliable regions. We erode mask boundaries, reject depth discontinuities, and divide the remaining masks into local parts whose intersection with observed support defines the alignment regions (\S \ref{sec:representation}).

Each retained part $r$ inherits the descriptor $e_r$ of its parent proposal. Let $\mathcal R$ be the retained parts, $\bar z_r$ the mean student embedding over a part's observed support, and $\mathcal S_r$ its sampled interior cells. Regional and local cosine losses are
\begin{equation}
 \begin{aligned}
 \mathcal L_{\rm reg}&=\avg_{r\in\mathcal R}[1-\cosim(\bar z_r,e_r)]\enspace,\\
 \mathcal L_{\rm loc}&=\avg_{r\in\mathcal R}\avg_{p\in\mathcal S_r}
 [1-\cosim(z_p,e_r)]\enspace .
 \end{aligned}
 \label{eq:alignment}
\end{equation}
The regional loss aligns pooled features, while the local loss aligns individual cells to the same detached teacher descriptor. An InfoNCE-style term~\cite{cpc}, $\mathcal L_{\rm con}$, contrasts the matching descriptor with eligible negatives at temperature 0.1, using only regions for which such negatives exist. Negatives must belong to a different semantic group and have teacher cosine similarity below 0.85.

The complete training objective combines the mask, descriptor-alignment, and contrastive losses as
\begin{equation}
 \mathcal L={}\lambda_s\mathcal L_{\rm sem}
 +\lambda_t\mathcal L_{\rm text}+\lambda_r\mathcal L_{\rm reg}
 +\lambda_l\mathcal L_{\rm loc}
 +\lambda_c\mathcal L_{\rm con} \enspace.
 \label{eq:total}
\end{equation}
\subsection{Training across beam layouts}
Beam-subset training varies the observed elevation layout of a scene using nonuniform subsets and calibration-derived patterns of real source beams. Each requested elevation selects the nearest available source beam, with out-of-coverage requests discarded and duplicate selections merged. The student receives the retained physical angles while its canonical grid remains fixed, varying density and coverage using actual returns. We maintain the support assignments from Section~\ref{sec:representation} and augment inputs and masks jointly, preserving region--descriptor associations.

\section{Experimental Evaluation}
\label{sec:experiments}

We evaluate semantic segmentation, transfer across physical sensors, and sensitivity to reduced beam density. SemanticKITTI and the sensor-transfer study use dataset annotations, whereas the indoor and beam-reduction studies measure agreement with SAM3 color pseudo-labels, termed \emph{teacher agreement}. All IoUs are given as percentages, with SemanticKITTI comparing pseudo-label training and KITTI fine-tuning and the other studies using our frozen network.

\subsection{Experimental setup}
\label{sec:experimental_setup}

We collected color LiDAR data using an Ouster OS0-128 mounted on a car or a Clearpath Jackal mobile robot. The car recordings cover forest, highway, urban street, and rural scenes. The Jackal recordings cover corridors and laboratories indoors, with additional outdoor runs on private roads and through areas with low vegetation.

\subsection{SemanticKITTI segmentation}

Table~\ref{tab:outdoor} compares our model with published supervised baselines on SemanticKITTI~\cite{semantickitti}, using baseline values reported by RangeSAM~\cite{rangesam}. Pseudo-label training achieves 43.04\% mIoU, increasing to 66.54\% after KITTI fine-tuning for a gain of 23.50 percentage points. Both rows average all 19 classes, including those with zero IoU, to retain the complete benchmark taxonomy. 
The class-wise results show that benchmark supervision substantially improves categories that are poorly captured by pseudo-label training. Parking, other ground, and motorcyclist rise from zero IoU to 48.08\%, 49.41\%, and 59.98\%, respectively, after KITTI fine-tuning. These changes are consistent with learning distinctions in the SemanticKITTI taxonomy that are weakly represented by the visual pseudo-labels, although overall mIoU remains below RangeFormer's reported 73.3\%.

\subsection{Indoor segmentation}
Our indoor evaluation uses scans from a separately collected Ouster OS0-128 recording excluded from training and validation. The collection pairs raw range, measured reflectivity, and calibrated beam geometry with associated color, enabling LiDAR predictions to be evaluated against visual pseudo-labels on the same returns. Our indoor dataset is available at \url{https://k-shenbagaraj.github.io/learn-from-color/data/}.

We segment chair, floor, table, wall, and person by assigning each return the highest text-query score from our model's 128-row LiDAR input. We use SAM3 on the associated color data to provide the pseudo-label reference, while its predictions from reflectivity images provide the comparison method. We evaluated both methods on the same pseudo-labeled returns within the canonical vertical field of view, using reference labels visually inspected for major errors without manual correction. The color and reflectivity SAM3 runs use fixed prompts and a mask threshold of 0.5, with no fine-tuning on the recording.

Our model achieves 69.44\% mIoU, compared with 32.76\% for SAM3 on reflectivity, with higher IoU in all five categories (Table~\ref{tab:indoor}). Agreement is strongest for wall and floor at 93.40\% and 87.34\%, respectively, while table remains the most difficult category at 30.86\%. This gap indicates that distilling color-derived supervision into a LiDAR-specific model is substantially more effective than directly applying SAM3 to a reflectivity image. In particular, the student can exploit LiDAR measurements and geometry rather than relying on reflectivity alone as an image-like input.
\begin{table}[t]
\centering\small
\caption{\parbox{\linewidth}{%
  \fontsize{8}{8.5}\selectfont
  ~\\[0.5em]
  \textbf{Indoor teacher agreement}
  \normalfont{
  to teacher-provided labels shows that our LiDAR-specific model substantially outperforms SAM3 applied directly to reflectivity. IoU (\%, higher is better) vs SAM3 color pseudo-labels on held-out Ouster OS0-128 scans. Both methods use LiDAR inputs at inference.}}
  }
\label{tab:indoor}
\setlength{\tabcolsep}{2pt}
\begin{tabular*}{\columnwidth}{@{\extracolsep{\fill}}l*{6}{r}@{}}
\toprule
Method & mIoU & Chair & Floor & Table & Wall & Person\\
\midrule
Ours & 69.44 & 55.80 & 87.34 & 30.86 & 93.40 & 79.77\\
SAM3 (refl.) & 32.76 & 17.00 & 34.88 & 16.41 & 38.88 & 56.64\\
\bottomrule
\end{tabular*}
\end{table}

\subsection{Transfer across physical LiDAR sensors}
Table~\ref{tab:transfer} evaluates the same frozen model across seven physical-sensor settings spanning SemanticKITTI, nuScenes~\cite{nuscenes}, PandaSet~\cite{pandasetdata}, GOOSE~\cite{goosedata}, SemanticPOSS~\cite{semanticpossdata}, and RELLIS-3D~\cite{rellisdata}. We use a pseudo-label-trained checkpoint for this study with no target-specific adaptation, allowing the study to examine reuse across these sensors and environments. 
The five fixed prompts vehicle, ground, building, person, and vegetation define a common taxonomy across datasets. Vehicle combines transport categories, ground covers paved and natural nonvegetated surfaces, person includes riders, and vegetation includes low plants and trees, with other labels ignored. For nuScenes, the building group uses the broader manmade category, making this correspondence approximate. We pool point-level confusion counts before computing class IoU and average only classes with ground-truth support, retaining genuine zero IoUs and marking absent classes with dashes. RELLIS therefore averages ground, person, and vegetation, while the other datasets average all five classes.

The evaluation comprises 4,071 SemanticKITTI scans, 914 nuScenes scans from 23 scenes, 2,400 PandaSet frames from 30 sequences, 961 GOOSE scans, 500 SemanticPOSS scans, and 2,413 Ouster and 2,404 Velodyne scans from RELLIS. The nuScenes and PandaSet samples come from their available labeled subsets, and sensor adapters reconstruct native angular layouts from calibration and acquisition metadata. Point predictions are scored against the original dataset labels, including the RELLIS Velodyne annotations transferred from Ouster by the dataset authors.

Under this five-class frozen-model evaluation, our model reaches 71.30\% mIoU on PandaSet, 55.13\% on GOOSE, 66.27\% on SemanticKITTI, 58.80\% on nuScenes, and 59.09\% on SemanticPOSS. RELLIS yields 48.37\% for Ouster and 42.03\% for Velodyne over its three supported classes. RELLIS ground IoU remains low at 5.03\% and 5.52\%, despite vegetation IoUs near 80\%, showing that transfer quality varies substantially by category.

The learned canonicalizer also outperforms both image resizing and hard angular projection across all sensor settings. Relative to resizing, learned residual aggregation improves mIoU by 5.70--19.86 points, and by 3.34--21.32 points over hard projection. These gains show that mapping sensors to a common grid alone is insufficient; learned aggregation of measurements across calibrated neighboring rays provides additional robustness to changes in physical sampling layout.

Collectively, these results show that a single frozen student model maintains useful semantic segmentation performance across datasets spanning substantially different physical LiDAR sensors, beam counts, and environments, without target-specific adaptation. This demonstrates cross-sensor and cross-dataset generalization rather than specialization to the training sensor or its sampling layout.
\begin{table}[t]
\centering
\caption{\parbox{\linewidth}{%
  \fontsize{8}{8.5}\selectfont
  ~\\[0.5em]
  \textbf{Frozen-model evaluation across physical LiDARs.}
  \normalfont{
  Learned residual aggregation consistently improves cross-sensor transfer over image resizing and hard angular projection. Resize uses image resizing, Hard uses calibrated angular projection, and Ours uses learned residual aggregation. Point IoU (\%, higher is better and highlighted in bold) under a shared taxonomy. Class IoUs are for Ours (Learned). RELLIS averages three supported classes, while the other rows average five. Bldg$^*$ uses the broader manmade label in nuScenes.}}
  }
\scriptsize
\label{tab:transfer}
\setlength{\tabcolsep}{2pt}
\renewcommand{\arraystretch}{1.15}
\begin{tabular*}{\columnwidth}{@{\extracolsep{\fill}}llrrrrrrrr@{}}
\toprule
\multicolumn{1}{c}{\multirow{2}{*}{Dataset}}
& \multicolumn{1}{c}{\multirow{2}{*}{Sensor}}
& \multicolumn{3}{c}{mIoU}
& \multicolumn{5}{c}{Ours (Learned): per-class IoU} \\
\cmidrule(lr){3-5}\cmidrule(lr){6-10}
& & Resize & Hard & Ours
& Veh. & Grnd. & Bldg$^*$ & Pers. & Veg. \\
\midrule
PandaSet & Pandar64   & 62.50 & 60.52 & \textbf{71.30} & 80.45 & 83.39 & 82.14 & 46.06 & 64.45 \\
GOOSE    & VLS-128    & 42.64 & 43.74 & \textbf{55.13} & 57.74 & 41.43 & 63.36 & 29.82 & 83.32 \\
KITTI    & HDL-64E    & 46.41 & 44.95 & \textbf{66.27} & 74.88 & 65.34 & 78.68 & 48.72 & 63.70 \\
RELLIS   & OS1-64     & 39.95 & 45.03 & \textbf{48.37} & ---   & 5.03  & ---   & 59.51 & 80.56 \\
POSS     & Pandora-40 & 51.63 & 50.91 & \textbf{59.09} & 36.48 & 72.45 & 68.36 & 49.53 & 68.62 \\
RELLIS   & VLP-32C    & 36.33 & 25.42 & \textbf{42.03} & ---   & 5.52  & ---   & 41.08 & 79.50 \\
nuScenes & HDL-32E    & 47.56 & 38.34 & \textbf{58.80} & 63.82 & 84.53 & 55.32 & 43.94 & 46.38 \\
\bottomrule
\end{tabular*}
\end{table}

\begin{figure*}[t]
\centering
\setlength{\abovecaptionskip}{2pt}
\includegraphics[width=.92\textwidth]{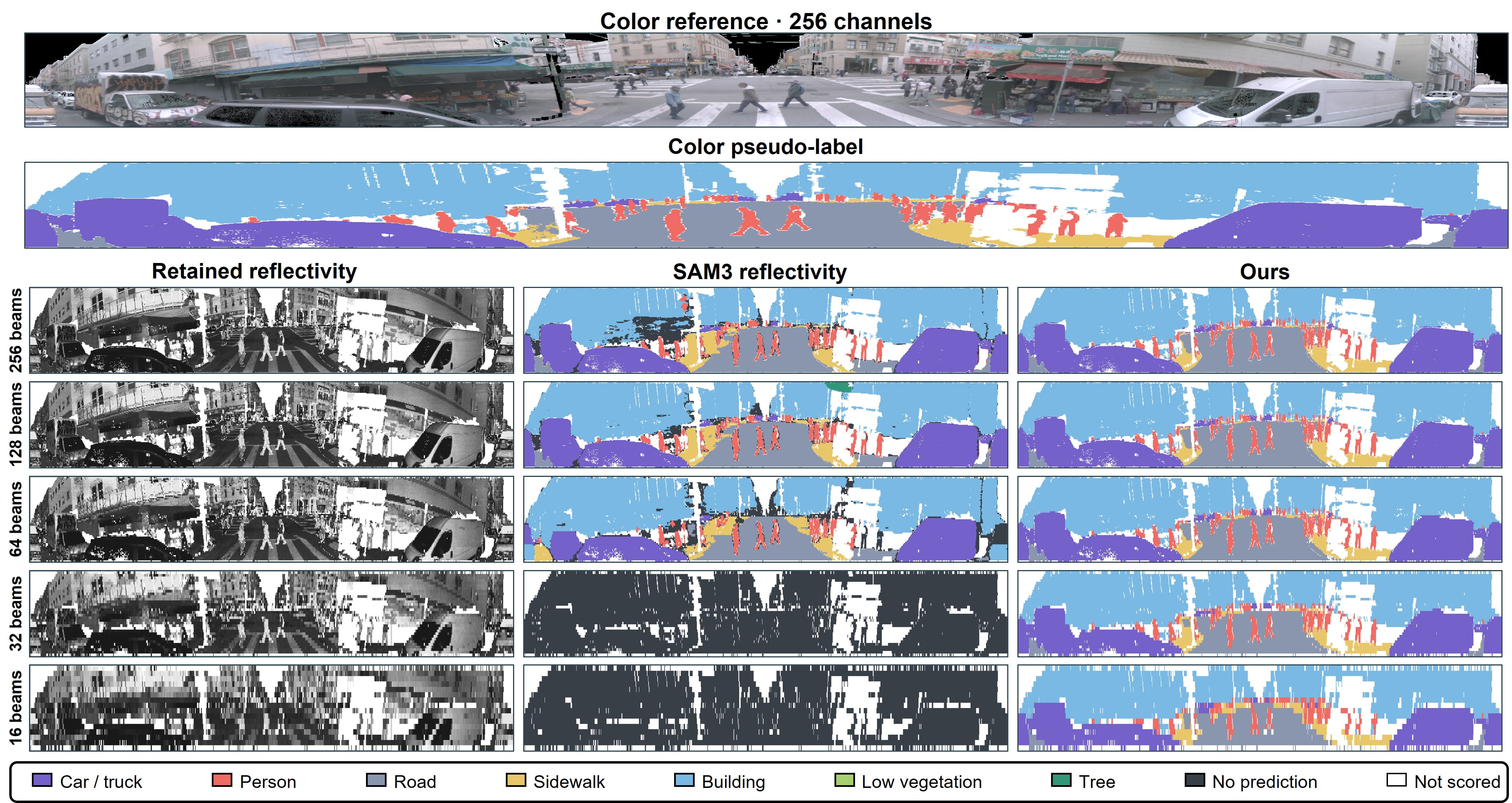}
\caption{\textbf{Qualitative segmentation under beam reduction.} Predictions and seven-class color pseudo-labels for a Chinatown scan at 256, 128, 64, 32, and 16 beams. The frame was selected from color previews before inference. The top panorama retains all $4096\times256$ color samples, and azimuth ordering is aligned across panels. White denotes unscored returns, and dark gray denotes no prediction. }
\label{fig:beams}
\end{figure*}

\begin{figure*}[t]
\centering
\includegraphics[width=.95\textwidth]{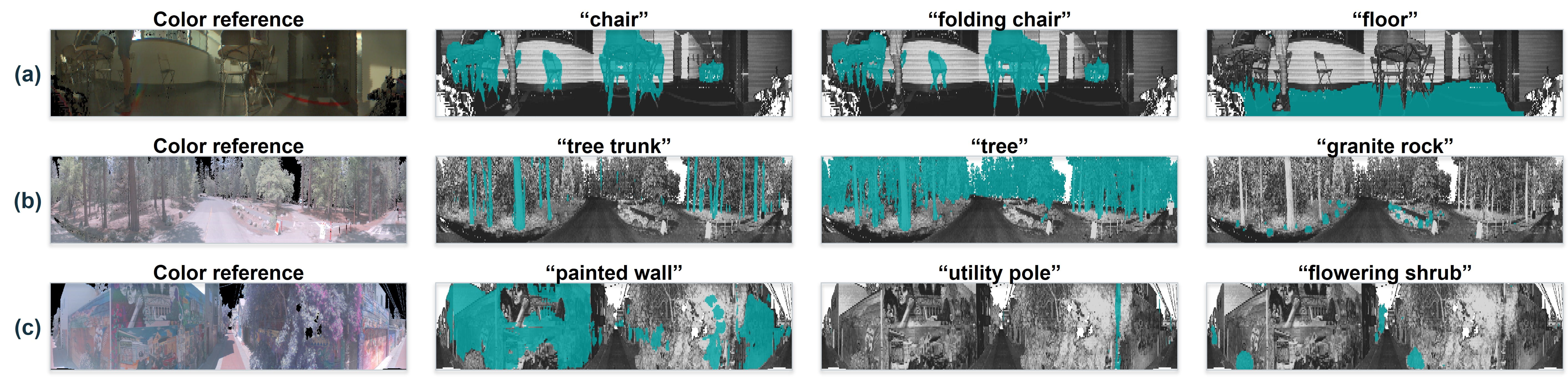}
\caption{\textbf{Text-conditioned segmentation with a frozen model.} Queries select indoor objects and outdoor regions from 64-beam LiDAR, with teal denoting selected returns and a 0.50 threshold for all classes. The indoor (a) and Balmy Alley (b) recordings are held out, while Yosemite (c) was used in training.}
\label{fig:queries}
\end{figure*}

\subsection{Beam reduction and deployment cost}
We assess sensitivity to reduced beam density by retaining calibrated source rows at 256, 128, 64, 32, and 16 beams (Table~\ref{tab:efficiency}). Five-class SAM3 color pseudo-labels from full-resolution panoramas of 15 scans in a held-out Ouster recording provide a fixed reference across these subsets. Labels are aligned through original point identifiers, and observed-return evaluation (\S\ref{sec:representation}) scores the retained color-valid, pseudo-labeled points. For the reflectivity comparison, SAM~3 receives inputs projected to a $128\times1024$ grid with nearest-row gap filling and standard image resizing.

All three backbone sizes achieve their highest reported agreement at 128 beams, with 67.38\% for Base, 71.44\% for Large, and 73.76\% for Huge+. 
Huge+ has the highest agreement among our variants at every tested beam count. As density decreases, the distilled LiDAR models degrade substantially more gracefully than applying SAM3 directly to reflectivity: at 32 beams, Huge+ retains 44.71\% mIoU while SAM3 falls to 1.49\%, and at 16 beams the values are 41.24\% and 0.50\%. This suggests that distilling color-derived supervision into a geometry-aware LiDAR representation provides substantially greater robustness to sparse angular sampling than treating reflectivity as an image at inference. 
Figure~\ref{fig:beams} shows the corresponding qualitative results.
\begin{table}[t]
\centering\footnotesize
\caption{\parbox{\linewidth}{%
  \fontsize{8}{8.5}\selectfont
  ~\\[0.5em]
  \textbf{Beam reduction and runtime on Ouster scans.}
  \normalfont{
  Our distilled LiDAR models remain effective at beam densities where SAM3 applied directly to reflectivity degrades sharply. Five-class teacher agreement (mIoU, \%, higher is better) and latency (ms/scan, lower is better) on an RTX 5090. Base, Large, and Huge+ denote the DINOv3 backbone sizes of our network. Accuracy and timing come from separate runs. SAM3 uses reflectivity.}}
  }
\label{tab:efficiency}
\label{tab:ablation}
\setlength{\tabcolsep}{2pt}
\begin{tabular}{@{}lrrrrrrrr@{}}
\toprule
 & \multicolumn{2}{c}{Base} & \multicolumn{2}{c}{Large} & \multicolumn{2}{c}{Huge+} & \multicolumn{2}{c}{SAM3}\\
\cmidrule(lr){2-3}\cmidrule(lr){4-5}\cmidrule(lr){6-7}\cmidrule(l){8-9}
Beams & mIoU & ms & mIoU & ms & mIoU & ms & mIoU & ms\\
\midrule
256 & 64.91 & 29.60 & 69.72 & 37.05 & 73.19 & 45.07 & 59.42 & 134.99\\
128 & 67.38 & 29.53 & 71.44 & 36.95 & 73.76 & 44.84 & 62.57 & 119.09\\
64 & 46.83 & 29.39 & 52.61 & 36.90 & 53.97 & 44.82 & 35.71 & 113.26\\
32 & 40.76 & 29.41 & 42.37 & 37.00 & 44.71 & 44.63 & 1.49 & 110.13\\
16 & 38.21 & 29.56 & 40.94 & 36.81 & 41.24 & 44.57 & 0.50 & 108.27\\
\bottomrule
\end{tabular}
\end{table}

Runtime is measured on an RTX 5090 with batch size one and five cached text prompts. Latency includes transfers, input preparation, inference, and point labeling, but excludes file decoding, beam selection, and prompt encoding. Because the canonical grid and backbone token count remain fixed, latency changes little with beam count. Huge+ takes 44.57--45.07\,ms per scan versus 108.27--134.99\,ms for SAM3, while Base and Large take approximately 30\,ms and 37\,ms.

\subsection{Text-conditioned segmentation}
Figure~\ref{fig:queries} illustrates how the same frozen network responds to queries for indoor objects, granite rock, and related concepts such as tree and tree trunk. The tree examples show how changing the query selects different semantic extents among concepts related to the training supervision. 

\section{Conclusion}

Our method distills pseudo-labels and language-aligned supervision from color LiDAR into a network for semantic and text-conditioned segmentation. Calibrated angular canonicalization provides a common representation across beam layouts, enabling the same network to process measurements from different LiDAR sensors. Experiments demonstrate transfer to multiple unseen datasets and show substantially greater robustness to reduced beam density than applying SAM3 directly to reflectivity. Together, these results establish color LiDAR as a source of supervision for queryable models deployed on existing LiDAR sensors without color input.

\bibliographystyle{IEEEtran}
\bibliography{references}
\end{document}